\documentclass[letterpaper, 10 pt, conference]{URL-ieeeconf}  

\IEEEoverridecommandlockouts                              

\usepackage{times}
\usepackage{textcomp}

\usepackage{amsmath}
\usepackage{amssymb}
\usepackage{amsfonts}
\usepackage{stmaryrd}  
\usepackage{latexsym}  

\usepackage{graphicx}
\usepackage{epsfig}
\usepackage{multirow}
\usepackage{tabularx}
\usepackage{adjustbox}
\usepackage{array}
\usepackage{booktabs}
\usepackage{siunitx}
\usepackage{subcaption}
\usepackage[table]{xcolor}

\usepackage[ruled]{algorithm2e}
\usepackage{algpseudocode}

\usepackage{pifont}
\usepackage{url}

\usepackage{cite}

\makeatletter
\let\NAT@parse\undefined
\makeatother

\usepackage{tikz}
\usepackage{pgfplots}
\usepackage{pgfplotstable}
\pgfplotsset{compat=1.18}

\usepackage{hyperref}
\hypersetup{
    colorlinks=false,
    pdfborder={0 0 1},
    linkbordercolor={1 0 0},
    citebordercolor={0 1 0},
    urlbordercolor={0 1 1}
}

\usepackage{cleveref}
\crefname{table}{Table}{Tables}
\Crefname{table}{Table}{Tables}

\newcommand{\secref}[1]{Sec.~\ref{#1}}

\definecolor{Gray1}{gray}{0.85}
\definecolor{Gray2}{gray}{0.65}

\newcommand{\cmark}{\ding{51}}

\usepackage{xcolor,colortbl}
\definecolor{Gray1}{gray}{0.85}
\definecolor{Gray2}{gray}{0.65}

\usepackage{pifont}
\title{\LARGE \bf

PATH: Probabilistic Assistance for Teleoperated Humanoids via Hierarchical Intent Beliefs
}

\author{Mincheol Kim$^{1*}$, Junwon Yang$^{2*}$, Gyuhyeun Song$^{1}$, Cheolmin Park$^{3}$, Chang Ki Sung$^{3}$, \\ Chanhyuk Lee$^{3}$, Carroll Eunbin Lee$^{3}$, Jun Seong Lee$^{3}$ and Hyun Myung$^{1, 3\dagger}$, \textit{Senior Member, IEEE}
 \thanks{$^\dagger$ Corresponding author: Hyun Myung, $^*$ These authors contributed equally to this work.}
 \thanks{$^{1}$Mincheol Kim, Mincheol Kim, Gyuhyeun Song and Hyun Myung are the Robotics Program, KAIST, Daejeon, 34141, Republic of Korea. {\tt\scriptsize \{kmc96, khsong07, hmyung\}@kaist.ac.kr}}%
 \thanks{$^{2}$ Junwon Yang is The department of Industrial and Systems Engineering, KAIST, Daejeon, 34141, Republic of Korea. {\tt\scriptsize yangjunwon1309@kaist.ac.kr}}
 \thanks{$^{3}$ Cheolmin Park, Chang Ki Sung, Chanhyuk Lee, Carroll Eunbin Lee, Jun Seong Lee, and Hyun Myung are the School of Electrical Engineering, KAIST, Daejeon, 34141, Republic of Korea. {\tt\scriptsize \{2002pcm, cs1032, bright2001, carroll, js.lee, hmyung\}@kaist.ac.kr}}
}

\begin{document}

\maketitle
\thispagestyle{empty}
\pagestyle{empty}


\begin{abstract}
Humanoid teleoperation is an important tool for collecting whole-body
manipulation demonstrations for large-scale robot learning.
However, most existing systems mainly focus on reproducing human motion.
For precise manipulation, even small errors in contact location or hand
orientation can cause the robot to miss the intended interaction.
We propose PATH, a belief-guided shared control framework that continuously
infers fine-grained manipulation intent from operator motion and 3-D scene
geometry.
PATH represents intent using an object belief, an object-conditioned contact
belief, and a separate hand-approach orientation belief.
It also uses an evidence-adaptive belief transition that adjusts belief
switching according to belief-weighted evidence dispersion.
The inferred intent is converted into a smooth task-space reference and mapped
to executable humanoid arm commands through constrained bimanual inverse
kinematics.
This separates responsive intent estimation from smooth physical execution.
Real-world humanoid manipulation experiments show that PATH reduces task
completion time, translational and rotational end-effector path lengths, and
trajectory jerk compared with matched teleoperation and conventional
reference-generation baselines.
Videos and additional results are available on our project website:
\url{https://path-icra.github.io/PATH/}
\end{abstract}

\section{Introduction}
\label{sec:introduction}

\begin{figure}[t]
\centering 
\begin{tabular}{c}
\includegraphics[width=0.95\linewidth]{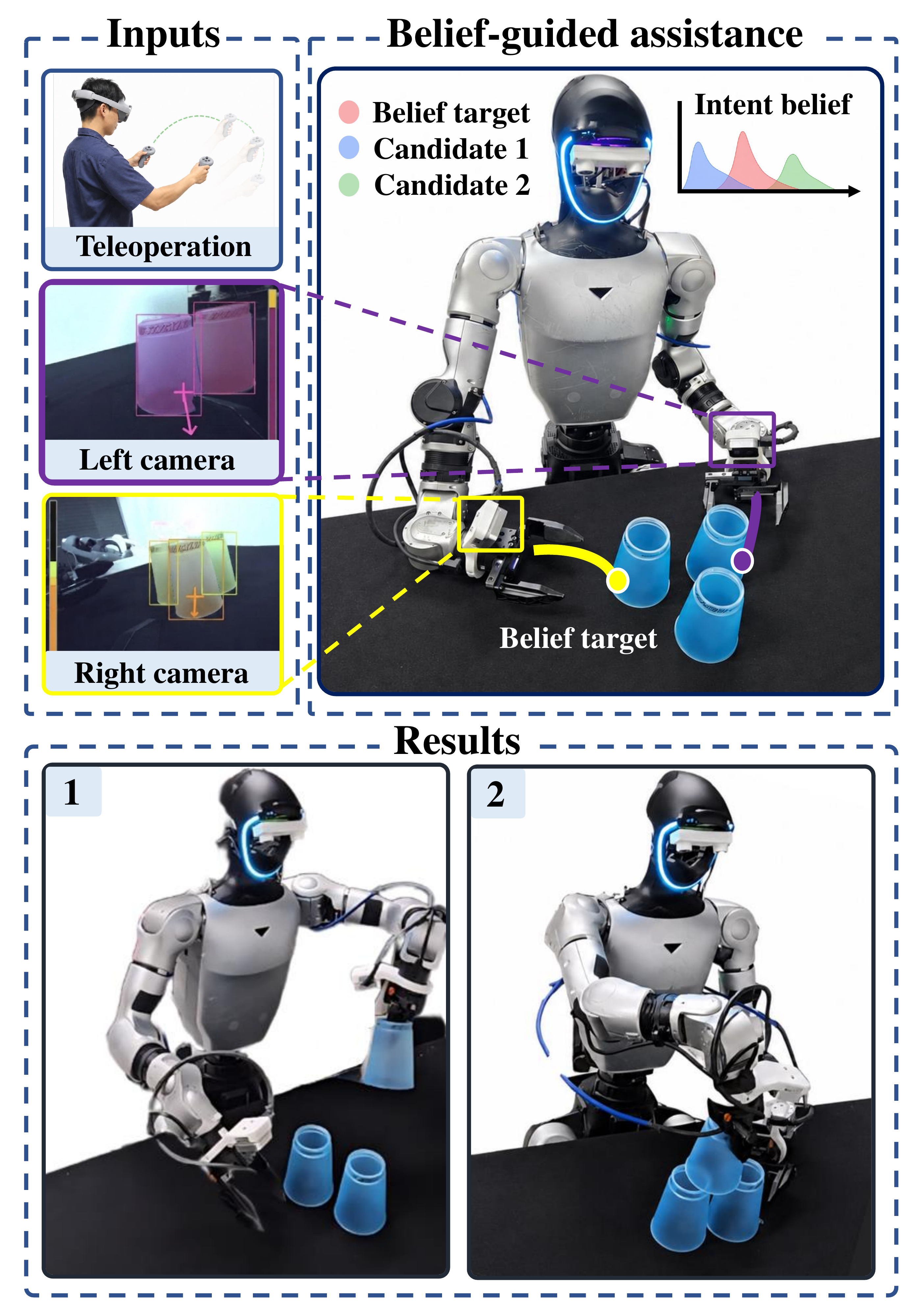} \vspace{-0.05in} \\ 
\end{tabular}
\captionsetup{font=footnotesize}
\caption{
Overview of PATH for belief-guided humanoid teleoperation.
PATH infers fine-grained manipulation intent from operator motion and 3-D scene
geometry, including the target object, interaction contact, and hand approach
orientation.
The inferred intent is used to generate smooth assistance toward the intended
interaction.
}
\vspace{-0.15in}
\label{fig:overview} 
\end{figure}

Recent advances in Vision Language Action (VLA) models have increased the
demand for diverse and high-quality robot demonstrations.
Teleoperation offers a practical way to collect such data because human
operators can directly demonstrate complex behaviors in real environments.
This approach is increasingly used for humanoid robots, where recent systems
collect whole-body manipulation demonstrations through human motion and VR interfaces~\cite{ze2025twist2,wu2026teleopit}.
Learning-based whole-body controllers further allow human motion to be mapped
to robot references and tracked on physical humanoids~\cite{he2024omnih2o,ze2025twist}.

These systems have greatly improved human-to-humanoid motion transfer.
Despite this progress, their robot references are still largely derived from
the operator's motion.
This can be a limitation for precise manipulation.
Human and robot bodies differ, so some tracking error remains even with a high-performance whole-body controller.
A small error in end-effector position can cause the hand to miss the intended
contact point, while a small orientation error can lead to an unstable or
failed grasp~\cite{li2025clone,wu2026teleopit}.
As a result, improving motion tracking alone does not fully solve the problem
of precise humanoid manipulation.

A complementary approach is to infer the manipulation intent behind the
operator's motion and use it to assist execution.
Recent studies use gaze, hand motion, scene information, and vision-language
models to estimate target objects, interaction locations, or higher-level
manipulation goals~\cite{zuo2026gaze2act,kim2026ahead,liu2025casper}.
These methods provide useful information beyond direct motion tracking.
However, identifying the target object alone is not enough to specify many
precise manipulation tasks.
The same object may contain several possible contact regions, and different
interactions may require different hand approaches.
Therefore, even if the correct object is identified, the robot can still
approach the wrong part of the object or use an unsuitable hand orientation.
Precise humanoid teleoperation must therefore reason about
\emph{what} object the operator intends to manipulate,
\emph{where} the interaction should occur, and
\emph{how} the hand should approach it.

Manipulation intent is also uncertain and can change as the task progresses.
Several targets may appear plausible while the hand is approaching an object,
and the intended target may change when the task moves to the next stage.
Previous shared-autonomy methods represent this uncertainty using
probabilistic beliefs over possible user goals~\cite{javdani2018shared},
and recent work has also considered changes in operator intent over time~\cite{song2024trajectron}.
In doing so, the system must keep the intent estimate stable despite noisy observations and update it quickly when the operator changes the target.
If the belief switches too easily, noisy observations can cause frequent target
changes.
If it switches too slowly, the system may continue to follow the previous
target after the operator has changed intent.
A fixed transition rate cannot easily balance these two requirements across
different observation conditions.

A separate challenge arises after the intent has been estimated.
Intent estimation and physical robot control operate at different time scales.
The estimated target may change quickly as new evidence arrives, while the
robot requires smooth and physically feasible motion.
If these target changes are directly reflected in the robot command, they can
produce repeated corrective motion even when the intent estimator is behaving
properly.
Making the estimator slower can reduce this effect, but it also reduces the
response to real changes in operator intent.
This suggests that responsive intent estimation and smooth physical execution
should be handled separately.

To address these challenges, we propose \textit{Probabilistic Assistance for Teleoperated Humanoids} (PATH), a belief-guided shared-control
framework for intent-aware humanoid teleoperation, as illustrated in
Fig.~\ref{fig:overview}.
PATH is built around three key design ideas.
First, \textit{Hierarchical Intent Belief Estimation} represents manipulation intent
using an object belief, an object-conditioned contact belief, and a separate
orientation belief.
This structure captures not only the intended object but also the intended
interaction location and hand approach.
Second, \textit{Evidence-Adaptive Belief Transition} adjusts how readily the belief can
switch according to the current evidence.
When the current evidence differs more strongly across competing hypotheses,
the belief can be redistributed more readily.
Third, \textit{Belief-Guided Shared Control} separates intent estimation from physical
execution.
The inferred intent is converted into a smooth task-space reference before it
is mapped to executable humanoid commands through constrained bimanual inverse
kinematics.

The main contributions of this work are:
\begin{itemize}
    \item We propose a structured probabilistic formulation for fine-grained
    manipulation intent using an object belief, an object-conditioned contact
    belief, and a separate orientation belief.
    These beliefs are estimated from human teleoperation motion and 3-D scene
    geometry.

    \item We introduce an evidence-adaptive belief transition that adjusts the
    switching transition using belief-weighted evidence dispersion.
    This allows the belief to redistribute according to differences in the
    current evidence instead of relying on a fixed transition rate.

    \item We develop a belief-guided shared-control framework that separates
    responsive intent estimation from smooth physical motion generation.
    The resulting task-space reference is mapped to executable humanoid
    commands through constrained bimanual inverse kinematics.
\end{itemize}
\section{Related Work}
\label{sec:related_work}

\subsection{Humanoid Teleoperation and Intent Inference}

Humanoid teleoperation has made rapid progress in transferring human motion to
physical humanoid robots.
Recent studies have enabled real-time whole-body motion transfer using learned
tracking policies and have connected teleoperation with humanoid skill learning~\cite{he2024h2o,he2024omnih2o,fu2024humanplus}.
Other work has further improved the robustness of whole-body tracking through
learned controllers, motion priors, and improved retargeting~\cite{ze2025twist,luo2026sonic,li2026telegate,araujo2025gmr}.

Teleoperation has also become an important tool for collecting humanoid
demonstration data.
Recent systems support portable VR interfaces, long-horizon teleoperation,
full-body control, and multimodal data collection for manipulation~\cite{li2025clone,ze2025twist2,robotics2024xr,wu2026teleopit,niu2026touchdreaming}.
These advances have greatly improved motion transfer and demonstration
collection.
However, many humanoid teleoperation systems still generate robot references
mainly from the operator's motion.
Precise manipulation often requires more than accurate motion tracking because
the robot must also understand which object is intended, where the interaction
should occur, and how the hand should approach the target.

Intent inference provides a way to estimate this information.
Classical methods maintain probabilistic beliefs over possible user goals and
update them from observed control inputs~\cite{javdani2018shared,jain2018recursive}.
More recent methods use behavioral and visual cues such as gaze, hand motion,
and scene information to estimate target objects, placement goals, and
interaction points~\cite{kim2026ahead,zuo2026gaze2act,aronson2022gaze}.

Still, manipulation intent is often represented as a task goal, a target
object, or a single interaction point.
This can be limiting because one object may contain several possible contact
regions, while the desired hand orientation may depend on a different geometric
structure in the scene.
PATH therefore models object and contact intent hierarchically while treating
orientation intent separately.
Some previous methods update goal beliefs over time, while other approaches model
intent changes or resolve ambiguity using hybrid or hierarchical models~\cite{javdani2018shared,jain2018recursive,gopinath2020active,huang2023hierarchical}.
A fixed transition rule applies the same switching tendency across different
observation conditions.
PATH instead adjusts the transition mixture according to the current evidence
using belief-weighted evidence dispersion.
This allows the belief to redistribute more readily when the current evidence
differs more strongly across competing hypotheses.

\subsection{Shared Autonomy for Robot Manipulation}

Shared autonomy combines human commands with autonomous assistance to reduce
operator effort and improve task execution~\cite{gopinath2017hitl}.
A common approach uses a belief over possible goals to determine how control is shared between the operator and the autonomous system.
Policy blending directly combines the operator command and the autonomous
command using an assistance weight~\cite{dragan2013policy}.
Recent methods adjust the amount of assistance using signals such as
situational confidence~\cite{zurek2021situational} or perception
uncertainty~\cite{lee2026spirit}.
This allows more control to return to the operator when the autonomous estimate
becomes less reliable.

Recent work has also explored learned models for generating assistance.
Diffusion-based methods guide operator commands toward demonstrated
behaviors~\cite{yoneda2023noise}.
Policy steering methods combine teleoperation commands with actions generated
by pretrained VLA policies~\cite{zhou2026saps}.
Another line of work guides robot motion through virtual fixtures or active
constraints~\cite{bowyer2014active}.
Although these methods generate assistance in different ways, many of them
combine human and autonomous control at the command or action level.

PATH takes a different approach by using the inferred intent to shape a desired
task space reference rather than directly blending it with the operator action.
The inferred target is first converted into a smooth reference before it is
executed by the robot.
This separates fast changes in intent estimation from physical motion
generation.
As a result, the intent estimate can remain responsive to changes in the
operator's intent, while the robot follows a smooth and feasible reference.
\section{The proposed method}
\label{sec:method}

\begin{figure*}[t]
\begin{center}
{
\begin{tabular}{c}
\includegraphics[width=0.95\linewidth]{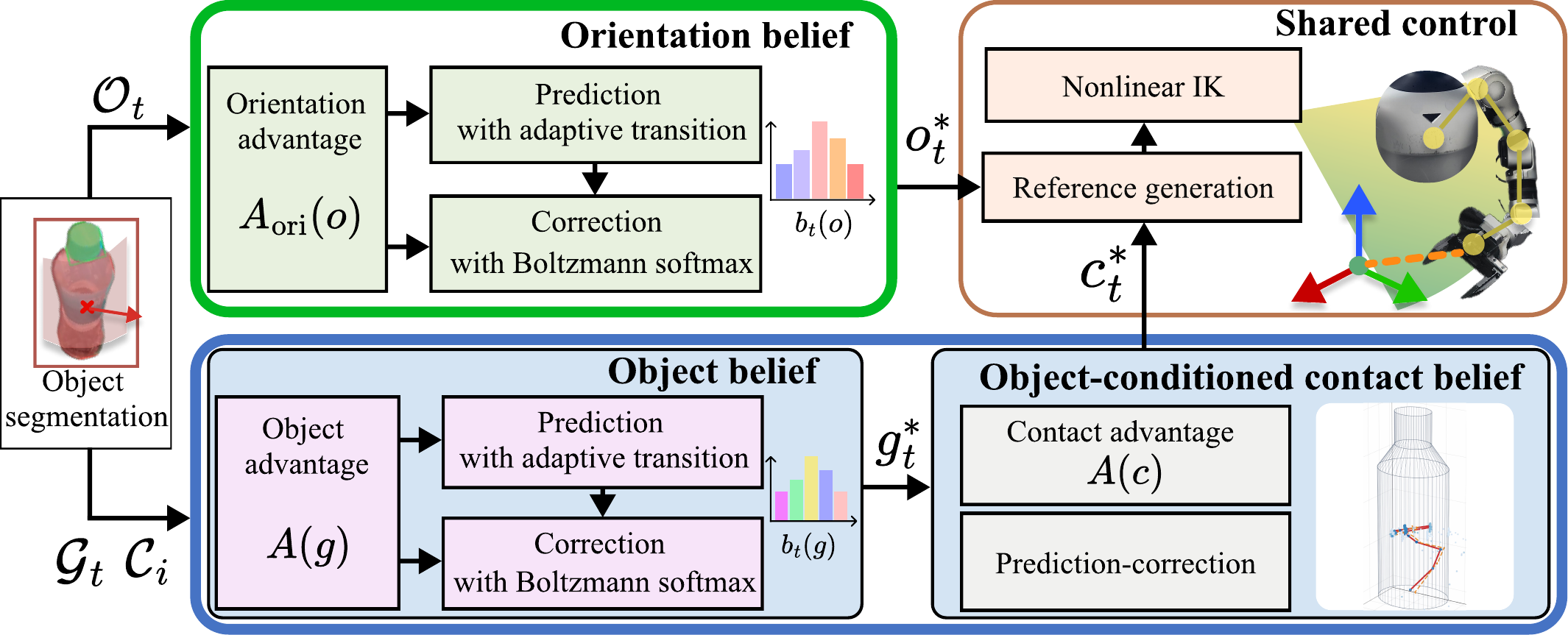} \\

\end{tabular}
}
\end{center}
\captionsetup{font=footnotesize}
\caption{
Overview of the PATH framework.
At time $t$, $\mathcal{G}_t=\{g_i\}$ denotes the candidate objects,
$\mathcal{C}_i=\{c_{i,j}\}$ the contact candidates associated with object
$g_i$, and $\mathcal{O}_t=\{o_k\}$ the orientation hypotheses.
$A(g)$, $A(c)$, and $A_{\mathrm{ori}}(o)$ denote the corresponding
advantage scores, while $b_t(g)$, $b_t(c|g)$, and $b_t(o)$ denote the object, contact, and orientation posteriors, respectively.
The selected hypotheses $g_t^{*}$, $c_t^{*}$, and $o_t^{*}$
represent the inferred object, contact, and orientation intents,
respectively.
These inferred targets are converted into a smooth task-space reference
and executed through bimanual nonlinear inverse kinematics.
}
\label{fig:teacher}
\vspace{-0.1in}
\end{figure*}

Our goal is to assist humanoid teleoperation by continuously inferring the operator's manipulation intent and using it to refine the commanded hand motion.
As shown in Fig.~\ref{fig:teacher}, PATH consists of three stages.
Probabilistic manipulation intent inference (\secref{sec:intent_inference}) estimates the intended object, contact, and hand
orientation from operator motion and 3-D scene geometry.
Belief guided shared reference generation
(\secref{sec:shared_reference}) converts this intent into a smooth task space
reference.
Bimanual humanoid control
(\secref{sec:bimanual_control}) then maps the reference to executable joint
commands through inverse kinematics.

\subsection{Probabilistic Manipulation Intent Inference}
\label{sec:intent_inference}

Scene perception provides segmented object instances and local 3-D surface
geometry.
At time $t$, let
$\mathcal{G}_t=\{g_i\}_{i=1}^{N_g}$ denote the $N_g$ candidate objects,
$\mathcal{C}_i=\{c_{i,j}\}_{j=1}^{N_i}$ the $N_i$ contact candidates
associated with object $g_i$, and
$\mathcal{O}_t=\{o_k\}_{k=1}^{N_o}$ the $N_o$ orientation hypotheses.
We write $\mathbf{x}(\cdot)\in\mathbb{R}^3$ for a hypothesis position, so
that $\mathbf{x}(g_i)$ is an object centroid and
$\mathbf{x}(c_{i,j})$ is a contact point.

For each hand, $\mathbf{p}_t^{\mathrm{cmd}}$ and $\mathbf{R}_t^{\mathrm{cmd}}$ denote the operator-commanded pose in the robot world frame, with corresponding linear and angular velocities $\mathbf{v}_t$ and $\boldsymbol{\omega}_t$. Inference is performed independently for the two hands.
The inference pipeline is maintained independently for the left and right
hands. Each segmented object defines an object hypothesis, feasible contacts are
sampled from its visible surface, and persistent planar primitives extracted
from the scene define orientation hypotheses.

\textbf{Hierarchical manipulation belief.}
An object label alone does not fully specify a manipulation because a single
object may admit multiple contact regions.
Therefore, we factor position intent into an object belief and an
object-conditioned contact belief,
\begin{equation}
b_t(g,c)
=
b_t(g)\,b_t(c\mid g),
\label{eq:hierarchical_belief}
\end{equation}
while maintaining a separate orientation belief $b_t(o)$.
This factorization restricts contact competition to candidates belonging to
the same object.
We represent orientation intent separately. This allows the hand approach to follow a geometric reference that is not necessarily defined by the target object.
 For example, a downward approach can be aligned with gravity across different objects.

\textbf{Object and contact evidence.}
The intended target cannot be identified reliably from distance alone.
Hand motion and geometric feasibility provide useful information during
different parts of the approach.
For a position hypothesis
$h\in\mathcal{G}_t\cup\mathcal{C}_i$, PATH combines these cues as
\begin{equation}
\begin{aligned}
A(h)
={}&
w_p A_{\mathrm{prox}}(h)
+w_d A_{\mathrm{dir}}(h)\\
&+
w_r A_{\mathrm{reach}}(h)
+w_{a} A_{\mathrm{align}}(h),
\end{aligned}
\label{eq:manipulation_advantage}
\end{equation}
where $w_p$, $w_d$, $w_r$, and $w_{a}$ are nonnegative weights.
The proximity term is
$A_{\mathrm{prox}}(h)
=\exp(-\|\mathbf{p}_t^{\mathrm{cmd}}-\mathbf{x}(h)\|/d_0)$,
where $d_0>0$ is a characteristic distance scale.
The direction term indicates which candidate the hand is approaching and is
defined as
$A_{\mathrm{dir}}(h)=
\hat{\mathbf{v}}_t^{\top}\hat{\mathbf{d}}_h$,
where
$\hat{\mathbf{v}}_t=\mathbf{v}_t/\|\mathbf{v}_t\|$
and $\hat{\mathbf{d}}_h$ is the unit vector from the hand toward
$\mathbf{x}(h)$.
The direction term is disabled below a minimum hand speed.
We also use reachability and local surface geometry to reduce the score of physically infeasible targets. $A_{\mathrm{reach}}(h)$ penalizes hypotheses outside the workspace of the
corresponding arm.
For contact hypotheses,
$A_{\mathrm{align}}(h)$ measures agreement between the hand approach axis and
the contact surface normal.
It is disabled when the surface estimate is unreliable and is zero for object
centroids.

\textbf{Orientation evidence.}
Manipulation often requires a specific hand approach direction relative to
the scene, such as a top-down or horizontal side approach with respect to a
tabletop.
Therefore, we represent orientation intent as a geometric relation between the
hand approach axis and a planar surface in the scene. Each orientation hypothesis
$o_k=(s_k,\mathrm{rel}_k)\in\mathcal{O}_t$
associates a persistent planar primitive $s_k$, with unit normal
$\hat{\mathbf{n}}(s_k)$, with a desired relation
$\mathrm{rel}_k\in\{\mathrm{par},\mathrm{perp}\}$.
Here, $\mathrm{par}$ and $\mathrm{perp}$ denote alignment parallel and perpendicular to the plane normal, respectively.

To evaluate each hypothesis, we measure how far the hand approach axis is from the satisfying desired relation.
Let $\hat{\mathbf{h}}_t=\mathbf{R}_t^{\mathrm{cmd}}\mathbf{e}_a$
denote the approach axis in the world frame.
Here, $\mathbf{e}_a$ is the local unit approach axis.
For $o=(s,\mathrm{rel})$, define
$\mu_t(o)=\hat{\mathbf{h}}_t^{\top}\hat{\mathbf{n}}(s)$.
The relation error is
\begin{equation}
e_t(o)=
\begin{cases}
1-\mu_t(o)^2,
&\text{if } \mathrm{rel}=\mathrm{par},\\[2pt]
\mu_t(o)^2,
&\text{if } \mathrm{rel}=\mathrm{perp}.
\end{cases}
\label{eq:relation_error}
\end{equation}
Thus, $e_t(o)\in[0,1]$ vanishes when the desired geometric relation is
satisfied.
The squared form is invariant to the sign of the estimated plane normal.

The relation error $e_t(o)$ indicates how well the current hand orientation
matches each geometric relation.
However, it does not show whether the hand is moving toward or away from that relation.
Therefore, we also use the rate of change of the relation error.
The alignment derivative is computed from the measured angular velocity as
$\dot{\mu}_t(o)=
(\boldsymbol{\omega}_t\times\hat{\mathbf{h}}_t)^{\top}
\hat{\mathbf{n}}(s)$,
which gives
$\dot e_t(o)=-2\mu_t\dot{\mu}_t$ for the parallel relation and
$\dot e_t(o)=2\mu_t\dot{\mu}_t$ for the perpendicular relation.

The orientation advantage is
\begin{equation}
\begin{aligned}
A_{\mathrm{ori}}(o)
={}&
-\ell\!\left(e_t(o)\right)\\
&+
w_{\mathrm{h}}
\left(1-e_t(o)\right)
\mathbf{1}\!\left[
\|\boldsymbol{\omega}_t\|<\omega_{\min}
\right]\\
&-
\frac{w_{\mathrm{c}}}
{\omega_{\mathrm{ref}}}
\dot e_t(o),
\end{aligned}
\label{eq:orientation_advantage}
\end{equation}
where $\ell$ is a scaled Huber loss defined by
$\ell(e)=e^2/(2\delta)$ for $e\leq\delta$ and
$\ell(e)=e-\delta/2$ otherwise, where $\delta>0$ is the transition threshold.
The weights $w_{\mathrm{h}}$ and $w_{\mathrm{c}}$ control the hold and
convergence terms.
Here, $\omega_{\min}$ is the stationary-hand threshold,
$\omega_{\mathrm{ref}}>0$ normalizes convergence, and
$\mathbf{1}[\cdot]$ is the indicator function.
The first term favors current alignment, the second favors alignment held by a
nearly stationary hand, and the third favors rotation that reduces $e_t(o)$.

\textbf{Belief-weighted evidence dispersion and update.}
A fixed transition rate cannot easily balance belief stability with rapid target changes.
Therefore, PATH adjusts its transition rate according to current evidence.
For a generic hypothesis set $\mathcal{H}$ containing $K$ candidates, let $\mathbf{b}_{t-1}\in\Delta^{K-1}$ denote the previous belief,
where $\Delta^{K-1}$ is the probability simplex over $K$ hypotheses. Before belief updating, the resulting advantages are temporally smoothed
using an exponential moving average (EMA), then scaled and clipped
for each hypothesis set.
We denote the resulting evidence vector by
$\widetilde{\mathbf{A}}_t\in\mathbb{R}^K$,
with component $\widetilde A_{t,m}$ for hypothesis $m$.
We compute belief-weighted evidence dispersion as the variance of the processed evidence under the previous belief as
\begin{equation}
\begin{aligned}
\bar A_t^{b}
&=
\sum_{m=1}^{K}
b_{t-1,m}\widetilde A_{t,m},\\
D_t
&=
\sum_{m=1}^{K}
b_{t-1,m}
\left(
\widetilde A_{t,m}-\bar A_t^{b}
\right)^2,\\
\lambda_t
&=
\lambda_0+\kappa D_t,\qquad
\rho_t=
\operatorname{clip}(\lambda_t\Delta t,0,1),
\end{aligned}
\label{eq:evidence_transition}
\end{equation}
where $\lambda_0$ is the nominal switching rate,
$\kappa \geq 0$ controls its sensitivity to evidence dispersion,
$\Delta t$ is the belief-update interval, and
$\operatorname{clip}(\cdot,0,1)$ bounds its argument to $[0,1]$.
Larger dispersion increases the switching-mixture coefficient until clipping saturates, giving greater weight to the switching transition. This statistic is motivated by the variance–mean relationship in selection dynamics~\cite{price1972fisher}. For fixed evidence, the continuous-time limit of our correction step satisfies $\dot{\bar A}^{b}=\beta\operatorname{Var}_{b}(\widetilde A)$, where $\beta>0$ is the inverse-temperature parameter and $\operatorname{Var}_{b}(\widetilde A)=\sum_{m=1}^{K}b_m(\widetilde A_m-\bar A^{b})^2$. In PATH, $D_t$ is evaluated under the previous belief before prediction and serves as a scheduling signal for the transition mixture.

The belief is updated using the predict--correct recursion
\begin{equation}
\label{eq:belief_recursion}
\begin{aligned}
\mathbf{b}_t^{-}
&=
\left[
(1-\rho_t)\mathbf{P}_0
+
\rho_t\boldsymbol{\Pi}_{\mathrm{sw}}
\right]
\mathbf{b}_{t-1},
\\
\mathbf{b}_t
&=
\operatorname{softmax}\!\left(
\log\mathbf{b}_t^{-}
+
\beta\widetilde{\mathbf{A}}_t\Delta t
\right),
\end{aligned}
\end{equation}
where $\mathbf{b}_t^{-}$ is the predicted belief, and
$\mathbf{P}_0$ and $\boldsymbol{\Pi}_{\mathrm{sw}}$ are the persistence
and switching transitions, respectively.

Persistence uses
$\mathbf{P}_0=\exp(\mathbf{Q}_0\Delta t)$ with
$\mathbf{Q}_0=
\varepsilon(K^{-1}\mathbf{1}\mathbf{1}^{\top}-\mathbf{I})$,
where $\varepsilon>0$ is the leakage rate.
The switching transition uses a softmax distribution shared across source hypotheses. It favors nearby position hypotheses along hand motion and orientation hypotheses with low and decreasing relation error.

The recursion is applied to $\mathcal{G}_t$, each $\mathcal{C}_i$, and
$\mathcal{O}_t$.
Applying it independently to each contact set produces
$b_t(c\mid g_i)$.
Contact candidates are matched across geometry updates based on proximity.
Matched candidates retain their belief, while unmatched candidates are
initialized with the minimum belief in the corresponding contact set.

The final intent hypotheses are selected as
\begin{equation}
\begin{aligned}
g_t^{*}
&=
\arg\max_{g\in\mathcal{G}_t}
b_t(g),\\
c_t^{*}
&=
\arg\max_{c\in\mathcal{C}_{g_t^{*}}}
b_t(c\mid g_t^{*}),\\
o_t^{*}
&=
\arg\max_{o\in\mathcal{O}_t}
b_t(o).
\end{aligned}
\label{eq:intent_selection}
\end{equation}
Here, $\mathcal{C}_{g_t^{*}}$ denotes the contact set matched with the
selected object, while orientation intent is selected independently of the
position hierarchy.

\subsection{Belief-Guided Shared Reference Generation}
\label{sec:shared_reference}

The belief estimator can react quickly when the inferred target changes.
However, directly applying these changes to the robot can produce abrupt motion.
Therefore, we convert the inferred intent into a smooth task-space reference before applying it to the robot.
For each assisted hand, the selected contact defines
$\mathbf{p}_t^{\mathrm{tgt}}=\mathbf{x}(c_t^{*})$ when the contact satisfies
the workspace and validity conditions and the hand is not currently holding an
object.
Otherwise, the original operator position command
$\mathbf{p}_t^{\mathrm{cmd}}$ is retained.
Similarly, let $o_t^{*}=(s_t^{*},\mathrm{rel}_t^{*})$ denote
the selected orientation hypothesis.
Define $\mathbf{a}_t=\mathbf{R}_t^{\mathrm{ref}}\mathbf{e}_a$
as the approach axis of the current robot orientation reference.
The relation-consistent orientation is
$\mathbf{R}_t^{\mathrm{rel}}
=\operatorname{Rot}_{\min}(\mathbf{a}_t,\mathbf{a}_t^{*})
\mathbf{R}_t^{\mathrm{ref}}$.
For $\mathrm{rel}_t^{*}=\mathrm{par}$, the target axis
$\mathbf{a}_t^{*}$ is the nearer of
$\pm\hat{\mathbf{n}}(s_t^{*})$.
A tie selects $+\hat{\mathbf{n}}(s_t^{*})$.
For $\mathrm{rel}_t^{*}=\mathrm{perp}$, $\mathbf{a}_t^{*}$
is the normalized projection of $\mathbf{a}_t$ onto the selected plane.
Assistance is suppressed when this projection is nearly zero.
The minimum-angle rotation resolves the unconstrained roll.
Rather than directly replacing the operator orientation, the assisted
orientation target is
\begin{equation}
\begin{aligned}
\mathbf{R}_t^{\mathrm{tgt}}
&=
\operatorname{Slerp}
\!\left(
\mathbf{R}_t^{\mathrm{cmd}},
\mathbf{R}_t^{\mathrm{rel}};
w_t
\right),\\
w_t
&=
w_t^{\mathrm{belief}}
w_t^{\mathrm{gate}},
\qquad
w_t\in[0,1].
\end{aligned}
\label{eq:orientation_target}
\end{equation}
Here, $\operatorname{Slerp}(\cdot)$ denotes spherical linear interpolation,
and $w_t^{\mathrm{belief}}$ is a hysteresis-smoothed function of the
posterior confidence of $o_t^{*}$.
Low confidence preserves more of the operator command, whereas high confidence
provides stronger assistance.
The gate $w_t^{\mathrm{gate}}$ suppresses assistance for temporally
inconsistent detections, excessive angular displacement, or discontinuous
target motion.
We define the task-space error maps
\begin{equation}
\mathbf{e}^{p}(\mathbf{p},\mathbf{p}')
=
\mathbf{p}-\mathbf{p}',
\quad
\mathbf{e}^{R}(\mathbf{R},\mathbf{R}')
=
\log_{\mathrm{SO}(3)}\!\big(\mathbf{R}\mathbf{R}'^{\top}\big),
\label{eq:error_maps}
\end{equation}
where $\log_{\mathrm{SO}(3)}(\cdot)$ denotes the logarithmic map used to
represent rotational error in the tangent space.
The same maps are reused in \secref{sec:bimanual_control} with different arguments.

For either
$\boldsymbol{\xi}_t\in\{\,
\mathbf{e}^{p}(\mathbf{p}_t^{\mathrm{ref}},\mathbf{p}_t^{\mathrm{tgt}}),\;
\mathbf{e}^{R}(\mathbf{R}_t^{\mathrm{ref}},\mathbf{R}_t^{\mathrm{tgt}})\,\}$,
the reference evolves according to
\begin{equation}
\ddot{\boldsymbol{\xi}}_t
+
2\zeta\omega_n
\dot{\boldsymbol{\xi}}_t
+
\omega_n^2
\boldsymbol{\xi}_t
=
\mathbf{0},
\label{eq:second_order_reference}
\end{equation}
where $\zeta$ is the damping ratio\footnote{In our implementation, $\zeta$ is chosen slightly above unity
to obtain a non-oscillatory reference response.} and $\omega_n>0$ is the natural frequency.
The same dynamics acts on $\mathbb{R}^3$ for position and on
$\mathfrak{so}(3)$ for orientation.
The target is held constant over each control interval, and the reference is
propagated using the exact discrete transition of the second-order system. The reference pose and velocity are retained when the target changes.
For orientation, the reference parameters are smoothly adjusted according to
$w_t$ so that changes in assistance authority remain continuous.

\subsection{Bimanual Humanoid Control}
\label{sec:bimanual_control}

The generated task-space references are converted into executable joint
commands by solving a nonlinear inverse-kinematics problem over both arms
jointly.
Let $\mathbf{q}\in\mathbb{R}^{14}$ denote the bimanual arm joint vector.
For each arm $i\in\{L,R\}$,
$\mathbf{p}_i(\mathbf{q})$ and $\mathbf{R}_i(\mathbf{q})$ denote the
end-effector position and orientation obtained from forward kinematics.

Using the error maps in~\eqref{eq:error_maps}, we define the tracking errors for each arm as
\begin{equation}
\mathbf{e}_i^{p}
=
\mathbf{e}^{p}\!\big(
\mathbf{p}_i(\mathbf{q}),\,
\mathbf{p}_{i,t}^{\mathrm{ref}}
\big),
\qquad
\mathbf{e}_i^{R}
=
\mathbf{e}^{R}\!\big(
\mathbf{R}_i(\mathbf{q}),\,
\mathbf{R}_{i,t}^{\mathrm{ref}}
\big).
\label{eq:ik_errors}
\end{equation}

We obtain the bimanual joint configuration by solving
\begin{equation}
\begin{aligned}
\mathbf{q}_t^{*}
=
\arg\min_{\mathbf{q}}\;
&
\sum_{i\in\{L,R\}}
\Big(
w_{\mathrm{pos}}\|\mathbf{e}_i^{p}\|_2^2
+
w_{\mathrm{ori}}\|\mathbf{e}_i^{R}\|_2^2
\Big)\\
&+
w_{\mathrm{reg}}\|\mathbf{q}\|_2^2\\
&+
w_{\mathrm{smooth}}
\|\mathbf{q}-\mathbf{q}_{t-1}^{*}\|_2^2
\\[2pt]
\text{s.t.}\quad
&
\mathbf{q}^{-}
\le
\mathbf{q}
\le
\mathbf{q}^{+}.
\end{aligned}
\label{eq:bimanual_ik}
\end{equation}
Here, $w_{\mathrm{pos}}$, $w_{\mathrm{ori}}$, $w_{\mathrm{reg}}$, and $w_{\mathrm{smooth}}$ weight
position tracking, orientation tracking, joint regularization, and temporal
smoothness, respectively.
$\mathbf{q}^{-}$ and $\mathbf{q}^{+}$ denote the joint limits.

We solve \eqref{eq:bimanual_ik} using IPOPT~\cite{wachter2006implementation} at every control step,
warm-started from $\mathbf{q}_{t-1}^{{*}}$.
The regularization resolves the redundancy of each seven-DoF arm, while the
temporal term favors the least-displaced solution between consecutive control
steps.
The lower body is controlled independently by the whole-body locomotion
controller.
\section{Experiments}
\label{sec:experiments}
\begin{table*}[t]
\centering
\captionsetup{font=footnotesize}
\caption{
Ablation of the belief components and evidence-adaptive belief transition on
the Bottle Opening task.
Pos., Ori., and Adapt. trans. denote the position belief, orientation belief,
and evidence-adaptive belief transition, respectively.
Thirty successful trials are analyzed per condition across three expert
operators.
Jerk denotes the normalized, dimensionless trajectory-jerk metric, scaled by
$10^{10}$ for readability.
All metrics are reported as mean values over the trials.
The best value in each column is shown in \textbf{bold}.
}
\vspace{-0.1in}

\setlength{\tabcolsep}{8pt}
\def\arraystretch{1.08}
\footnotesize

\resizebox{\linewidth}{!}{%
\begin{tabular}{l|ccc|c|c|cc}
\toprule
\multirow{2}{*}{Method}
& \multicolumn{3}{c|}{Belief components}
& \multirow{2}{*}{Completion time (s)$\downarrow$}
& \multicolumn{1}{c|}{Motion smoothness}
& \multicolumn{2}{c}{Motion efficiency} \\
\cmidrule(lr){2-4}
\cmidrule(lr){6-6}
\cmidrule(lr){7-8}
& Pos.
& Ori.
& Adapt. trans.
&
& Jerk ($\times10^{10}$)$\downarrow$
& Trans. path (m)$\downarrow$
& Rot. path (rad)$\downarrow$ \\
\midrule

Teleoperation
& 
& 
&
& $39.90$
& $4.328$
& $3.970$
& $37.490$ \\

\midrule

Pos. Belief
& \cmark
&
&
& $35.90$
& $2.168$
& $4.290$
& $37.240$ \\

Ori. Belief
&
& \cmark
&
& $37.30$
& $2.760$
& $4.810$
& $39.120$ \\

PATH w/o Adapt. Trans.
& \cmark
& \cmark
&
& $29.10$
& $1.018$
& $3.730$
& $31.240$ \\

\midrule

PATH w/o Ori.
& \cmark
&
& \cmark
& $34.30$
& $2.419$
& $4.390$
& $36.260$ \\

PATH w/o Pos.
&
& \cmark
& \cmark
& $31.30$
& $1.555$
& $3.910$
& $33.750$ \\

\rowcolor{gray!15}
\textbf{PATH}
& \cmark
& \cmark
& \cmark
& $\mathbf{26.00}$
& $\mathbf{0.805}$
& $\mathbf{3.070}$
& $\mathbf{26.510}$ \\

\bottomrule
\end{tabular}%
}

\label{tab:ablation}
\end{table*}
\begin{figure*}[t]
\begin{center}
{
\begin{tabular}{c}
\includegraphics[width=0.90
\linewidth]{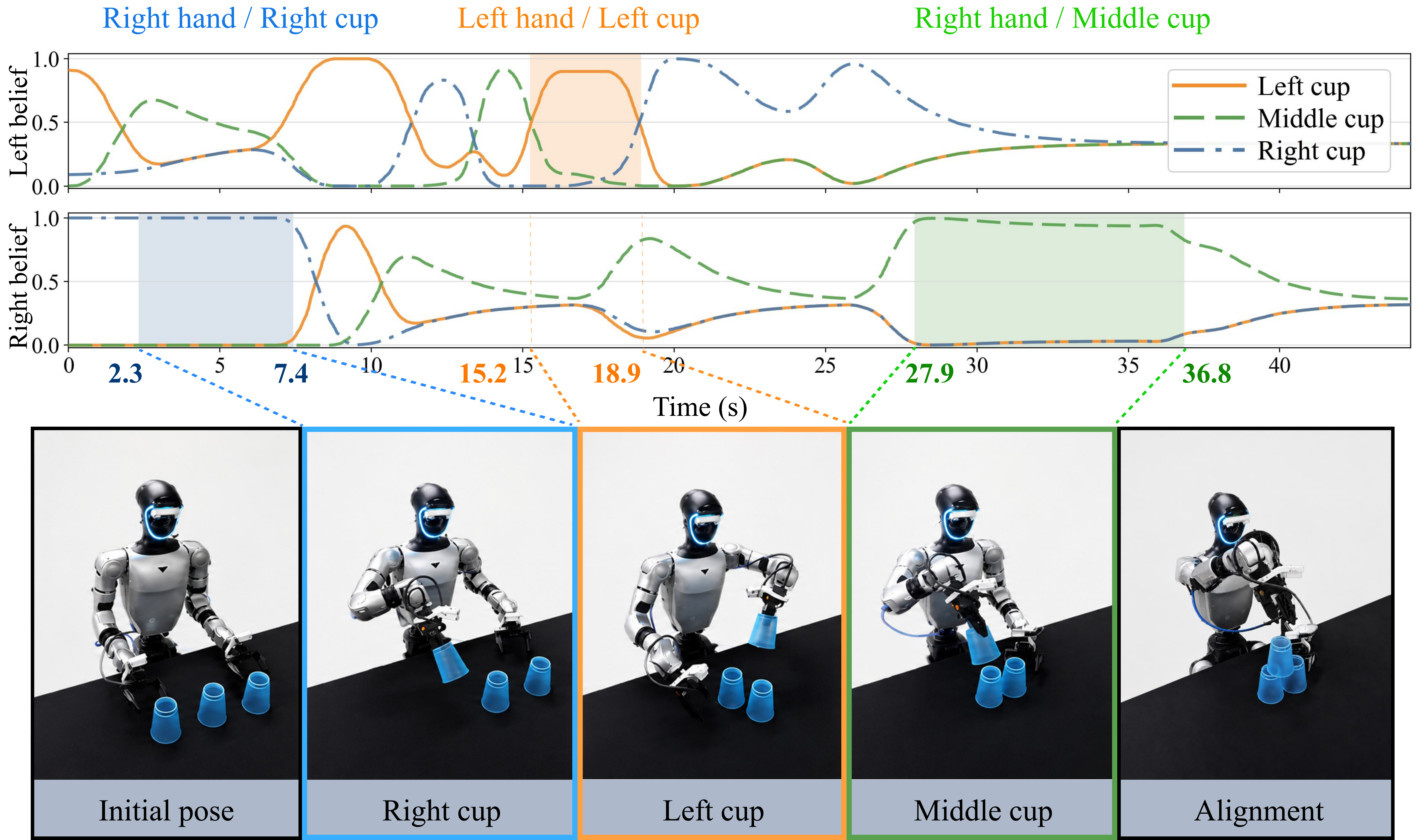} \\

\end{tabular}
}
\end{center}
\captionsetup{font=footnotesize}
\caption{
Temporal evolution of hand-specific object beliefs during Sequential Cup
Stacking.
The top plots show the posterior probabilities over the right, left, and
middle cup hypotheses for the left and right hands during a representative
trial.
Highlighted intervals correspond to the manipulation stages illustrated by
the robot snapshots below.
The belief remains concentrated on a dominant object within each stage and is
redistributed among competing hypotheses around target transitions. }
\label{fig:belief_evolution}
\vspace{-0.1in}
\end{figure*}

We evaluate PATH on real-world humanoid manipulation through four complementary
evaluations: intent-belief ablation, temporal belief analysis,
reference-generation comparison, and comparison with existing humanoid
teleoperation systems.

\textbf{Platform and Tasks.}
All experiments are conducted on a Unitree G1 humanoid robot teleoperated
through a Galaxy XR headset, with two Intel RealSense D405 RGB-D cameras
mounted on the wrists.
Object masks from SAM3~\cite{carion2026sam} define segmented object instances,
while the wrist-mounted RGB-D observations provide the local scene geometry
used to construct contact and orientation hypotheses.
For PATH and the matched teleoperation baseline, the resulting task-space
references are executed through the bimanual inverse-kinematics controller
described in Sec.~\ref{sec:method}.

We consider two manipulation tasks.
\textit{Bottle Opening} requires precise position and orientation control across
multiple interaction stages and is used for component ablation and
reference-generation evaluation.
\textit{Sequential Cup Stacking} requires repeated target changes while
manipulating multiple cups and is used for temporal-belief analysis and
end-to-end teleoperation evaluation.
We focus on execution quality conditional on successful task completion,
including completion time, trajectory smoothness, motion efficiency, and
reference-tracking accuracy.
Because task success in teleoperation reflects both robot assistance and
operator-dependent intent and execution, success rate is not used as an
evaluation metric.
For each condition, operators repeat the task until the required number of
successful trials is collected, and all reported metrics are computed from
these successful trials.

\subsection{Intent Belief Evaluation}
\label{sec:exp-belief}
\begin{table*}[t]
\centering
\captionsetup{font=footnotesize}
\caption{
Comparison of reference-generation strategies on the Bottle Opening task.
Thirty successful trials are analyzed per condition across three expert
operators.
All conditions use the same belief-estimation and downstream inverse-kinematics
pipelines and differ only in how the inferred target is converted into the
commanded task-space reference.
Jerk denotes the normalized, dimensionless trajectory-jerk metric, scaled by
$10^{10}$ for readability.
Torque RMS and cumulative absolute torque characterize average and total
actuation demand over the task, respectively.
All metrics are reported as mean values over the trials, and the best value
in each column is shown in \textbf{bold}.
}
\vspace{-0.1in}

\setlength{\tabcolsep}{5pt}
\def\arraystretch{1.08}
\footnotesize

\resizebox{\linewidth}{!}{%
\begin{tabular}{l|c|c|cc|cc}
\toprule
\multirow{2}{*}{Method}
& \multicolumn{1}{c|}{Task performance}
& \multicolumn{1}{c|}{Motion smoothness}
& \multicolumn{2}{c|}{Actuation demand}
& \multicolumn{2}{c}{Motion efficiency} \\
\cmidrule(lr){2-2}
\cmidrule(lr){3-3}
\cmidrule(lr){4-5}
\cmidrule(lr){6-7}

& Time (s)$\downarrow$
& Jerk ($\times10^{10}$)$\downarrow$
& $\tau_{\mathrm{RMS}}$ (Nm)$\downarrow$
& Cum. $|\tau|$ (N$\cdot$m$\cdot$s)$\downarrow$
& Trans. path (m)$\downarrow$
& Rot. path (rad)$\downarrow$ \\
\midrule

Alpha Blend
& $32.65$
& $0.521$
& $3.833$
& $1280.6$
& $4.925$
& $39.062$ \\

Alpha Blend + LPF
& $30.35$
& $0.424$
& $3.976$
& $1229.3$
& $4.338$
& $34.654$ \\

\rowcolor{gray!15}
\textbf{PATH (Ours)}
& $\mathbf{22.70}$
& $\mathbf{0.109}$
& $\mathbf{3.688}$
& $\mathbf{879.7}$
& $\mathbf{3.432}$
& $\mathbf{27.764}$ \\

\bottomrule
\end{tabular}%
}

\label{tab:reference_generation}
\end{table*}
\begin{table*}[t]
\centering
\captionsetup{font=footnotesize}
\caption{
Comparison with existing teleoperation systems on the Sequential Cup Stacking
task.
Fifteen successful trials are analyzed per condition across three expert
operators.
SONIC~\cite{luo2026sonic} and TWIST2~\cite{ze2025twist2} provide system-level references, while XR-Teleop~\cite{robotics2024xr} serves as
the matched baseline using the same retargeting and inverse-kinematics pipeline
as PATH but without intent-guided assistance.
Jerk denotes the normalized, dimensionless trajectory-jerk metric scaled by
$10^{10}$.
Ref. trans. error and Ref. ori. error denote end-effector tracking errors
relative to each method's commanded task-space reference.
Values are means over all trials; the best value in each column is shown in
\textbf{bold}.
}
\vspace{-0.1in}

\setlength{\tabcolsep}{5pt}
\renewcommand{\arraystretch}{1.08}
\footnotesize

\resizebox{\linewidth}{!}{%
\begin{tabular}{l|c|c|cc|cc}
\toprule
\multirow{2}{*}{Method}
& \multicolumn{1}{c|}{Task performance}
& \multicolumn{1}{c|}{Motion smoothness}
& \multicolumn{2}{c|}{Motion efficiency}
& \multicolumn{2}{c}{Reference tracking} \\
\cmidrule(lr){2-2}
\cmidrule(lr){3-3}
\cmidrule(lr){4-5}
\cmidrule(lr){6-7}

& Time (s)$\downarrow$
& Jerk ($\times10^{10}$)$\downarrow$
& Trans. path (m)$\downarrow$
& Rot. path (rad)$\downarrow$
& Ref. trans. error (m)$\downarrow$
& Ref. ori. error (deg)$\downarrow$ \\
\midrule

SONIC~\cite{luo2026sonic}
& $64.18$
& $15.751$
& $11.089$
& $43.518$
& $0.213$
& $40.28$ \\

TWIST2~\cite{ze2025twist2}
& $56.42$
& $13.946$
& $8.151$
& $33.057$
& $0.266$
& $45.95$ \\

XR-Teleop~\cite{robotics2024xr}
& $55.04$
& $3.838$
& $6.062$
& $34.267$
& $0.034$
& $4.74$ \\

\rowcolor{gray!15}
\textbf{PATH (Ours)}
& $\mathbf{42.82}$
& $\mathbf{1.289}$
& $\mathbf{5.658}$
& $\mathbf{27.228}$
& $\mathbf{0.033}$
& $\mathbf{4.29}$ \\

\bottomrule
\end{tabular}%
}

\label{tab:teleop_comparison}
\vspace{-0.1in}
\end{table*}

We first evaluate the proposed intent-belief formulation on Bottle Opening.
Each of three expert operators contributes ten successful trials per condition,
yielding thirty successful trials for each configuration.
Table~\ref{tab:ablation} compares isolated position and orientation beliefs,
leave-one-component-out variants, and the complete PATH configuration.

The position and orientation beliefs reduce completion time and trajectory jerk,
but neither consistently shortens both translational and rotational paths,
reflecting their complementary roles in determining \emph{where} to interact
and \emph{how} to approach.
Combining both beliefs further improves performance, and the complete PATH
configuration achieves the lowest mean value across all reported metrics.
Relative to unassisted teleoperation, PATH reduces completion time by
$34.8\%$, normalized jerk by $81.4\%$, and translational and rotational path
lengths by $22.7\%$ and $29.3\%$, respectively.
Adding the evidence-adaptive transition to the combined belief configuration
further improves all four metrics.

We also examine the temporal behavior of the inferred intent during Sequential
Cup Stacking.
As shown in Fig.~\ref{fig:belief_evolution}, the left- and right-hand beliefs
remain concentrated on dominant targets during sustained interaction and
redistribute around target transitions.
The two hands maintain independent belief trajectories, showing that PATH
preserves stable intent estimates while adapting when the intended object
changes.

\subsection{Reference Generation}
\label{sec:exp-control}

We next isolate the proposed second-order reference-generation strategy by
comparing it with direct confidence-dependent alpha blending~\cite{dragan2013policy} and the same strategy followed by a low-pass filter
(LPF).
All methods use the same belief-estimation pipeline and downstream
inverse-kinematics stack and differ only in how the inferred target is converted
into the commanded task-space reference.

Table~\ref{tab:reference_generation} shows that the PATH reference generator
achieves the lowest mean value across all reported metrics.
Relative to direct blending, completion time decreases from
$32.65\,\mathrm{s}$ to $22.70\,\mathrm{s}$, a $30.5\%$ reduction, while
normalized jerk decreases from $0.521\times10^{10}$ to
$0.109\times10^{10}$, a $79.1\%$ reduction.
Adding an LPF reduces jerk to $0.424\times10^{10}$, suggesting that part of the
roughness of direct blending originates from high-frequency variations in the
commanded reference.

Unlike the LPF, which smooths the reference after blending, the proposed
second-order dynamics maintain an internal velocity state and preserve
reference continuity when the inferred target changes.
Relative to direct blending, PATH also reduces translational and rotational
path lengths by $30.3\%$ and $28.9\%$, respectively.
The simultaneous reductions in completion time, jerk, and path length indicate
that smoother execution is achieved without slowing task completion.

Cumulative absolute torque decreases by $31.3\%$, while torque RMS remains
similar across the three strategies, suggesting that the lower cumulative
actuation demand mainly results from shorter execution and reduced corrective
motion rather than lower instantaneous joint loading.
Overall, these results support separating responsive intent inference from
second-order reference dynamics that smoothly transfer assistance to the robot.

\subsection{Comparison with Existing Teleoperation Systems}
\label{sec:exp-comparison}

Finally, we evaluate the complete PATH framework on Sequential Cup Stacking,
which contains repeated target changes within a single manipulation sequence
and therefore evaluates the combined effects of temporal intent inference,
belief-guided reference generation, and humanoid execution.

Table~\ref{tab:teleop_comparison} compares PATH with
SONIC~\cite{luo2026sonic}, TWIST2~\cite{ze2025twist2}, and
XR-Teleop~\cite{robotics2024xr}.
SONIC~\cite{luo2026sonic} and TWIST2~\cite{ze2025twist2} use different teleoperation and low-level control pipelines
and are therefore treated as system-level external references.
XR-Teleop~\cite{robotics2024xr} uses the same retargeting and inverse-kinematics stack as PATH but
without intent-guided assistance and therefore serves as the matched baseline.

PATH achieves the lowest mean value across all reported metrics.
Compared with XR-Teleop~\cite{robotics2024xr}, completion time decreases by $22.2\%$, while
translational and rotational path lengths decrease by $6.7\%$ and $20.5\%$,
respectively.
Normalized jerk decreases from $3.838\times10^{10}$ to
$1.289\times10^{10}$, corresponding to a $66.4\%$ reduction, while PATH
maintains slightly lower translational and orientation reference-tracking errors.

The larger improvements in rotational motion and trajectory smoothness are
consistent with the roles of orientation-aware assistance and second-order
reference generation.
Importantly, PATH and XR-Teleop~\cite{robotics2024xr} exhibit similar reference-tracking errors,
indicating that the gains are not primarily due to improved low-level tracking.
Because XR-Teleop~\cite{robotics2024xr} shares the same retargeting and inverse-kinematics stack,
this matched comparison supports the benefit of PATH's intent-guided assistance
and reference-generation framework, while SONIC~\cite{luo2026sonic} and TWIST2~\cite{ze2025twist2} provide broader
system-level references.
\section{Conclusion}

We proposed PATH, a belief-guided shared-control framework for precise humanoid
teleoperation that represents manipulation intent using hierarchical object and
object-conditioned contact beliefs together with a separate orientation belief.
PATH combines evidence-adaptive belief transition with smooth task-space
reference generation for bimanual execution.
Real-world experiments on Bottle Opening and Sequential Cup Stacking showed
reduced completion time, end-effector motion, and trajectory jerk compared with
matched teleoperation and conventional reference-generation baselines.
While the current evaluation mainly focuses on upper-body manipulation, future
work will extend PATH to whole-body teleoperation tasks requiring coordinated
locomotion and manipulation.




{\small
\bibliographystyle{URL-IEEEtrans}
\bibliography{URL-bib}
}

\addtolength{\textheight}{-12cm}   %
                                  %

\end{document}